\documentclass[11pt]{article}
\PassOptionsToPackage{table}{xcolor}
\usepackage[final]{acl}

\usepackage{times}
\usepackage{latexsym}

\usepackage[T1]{fontenc}

\usepackage[utf8]{inputenc}

\usepackage{microtype}

\usepackage{inconsolata}

\usepackage{graphicx}
\graphicspath{{figures/}}
\usepackage{xspace}
\usepackage{xcolor}
\usepackage{algorithm}
\usepackage{algorithmic}
\usepackage{amssymb}
\usepackage{paralist}

\usepackage{amsmath}
\usepackage{newfloat}
\usepackage{listings}
\DeclareCaptionStyle{ruled}{labelfont=normalfont,labelsep=colon,strut=off} 
\floatstyle{ruled}
\newfloat{listing}{tb}{lst}{}
\floatname{listing}{Listing}

\usepackage{booktabs}   
\usepackage{multirow}   
\usepackage{threeparttable}
\usepackage{makecell}
\usepackage{arydshln}
\usepackage{array, tabularx}
\usepackage{subcaption}
\usepackage{wrapfig}
\newcolumntype{C}{>{\centering\arraybackslash}X}  
\newcolumntype{V}{!{\vrule width\arrayrulewidth}}
\newcolumntype{M}{>{\centering\arraybackslash\large}p{1.05cm}}
\definecolor{lightgray}{gray}{0.90}       

\usepackage[most]{tcolorbox} 
\tcbset{
  colback=white,          
  colframe=black!35,      
  boxrule=0.5pt,          
  arc=1pt,                
  left=6pt,right=6pt,     
  top=4pt,bottom=4pt,
  before skip=6pt,        
  after skip=6pt,
  enhanced,
  breakable               
}

\newenvironment{PathExampleBox}[1][]{%
  \begin{tcolorbox}[title={#1}, fonttitle=\bfseries, width=\linewidth]
}{%
  \end{tcolorbox}
}

\usepackage{booktabs,tabularx,siunitx}
\definecolor{bestcolor}{HTML}{CCE5FF}   
\definecolor{secondbestcolor}{HTML}{FFE5CC} 

\newcommand{\secondbest}[1]{\underline{#1}}

\newcommand{\openreview}{\texttt{OpenReview}\xspace}

\newcommand{\open}{
{\texttt{PaperPred}}\xspace}

\title{
Streamlining Reviewers' Efforts:\\Confidence-Stratified Acceptance Prediction for Peer Review
}

\author{
  \textbf{Feng He}\textsuperscript{1}\thanks{Feng He and Weihe Zhai contributed equally to this work.},
  \textbf{Weihe Zhai}\textsuperscript{2,*},
  \textbf{Hongyuan Zhai}\textsuperscript{3},
  \textbf{Eryk Majoch}\textsuperscript{1}, \\
  \textbf{Arkaitz Zubiaga}\textsuperscript{3},
  \textbf{Chengjie Sun}\textsuperscript{2},
  \textbf{Bingquan Liu}\textsuperscript{2},
  \textbf{Zhixue Zhao}\textsuperscript{1} \\
  \textsuperscript{1}University of Sheffield \quad
  \textsuperscript{2}Harbin Institute of Technology \\
  \textsuperscript{3}Queen Mary University of London }

\begin{document}
\maketitle
\begin{abstract}
The rapid growth in AI conference submissions is driving interest in AI-assisted reviewing systems. Prior work has explored generating review comments and paper summaries; however, accurate, direct acceptance prediction offers distinct practical value. Predicting peer-review outcomes requires reasoning over complex, long-context manuscripts that contain both textual arguments and visual evidence. To this end, we introduce \open, a novel framework for automated acceptance prediction. Our method incorporates visual evidence by distilling figures into structured textual surrogates via \textbf{Interleaved Figure--Text Serialization}. To address label noise inherent in ``borderline'' papers, we further propose a training objective that combines Vocabulary-Decoupled Label Loss with \textbf{Acceptance Boundary Reweighting}, focusing learning on the most brittle decision regions. Experiments on ICLR submissions show that \open consistently outperforms text-only backbones, strong end-to-end vision-language models (VLMs), and prior state-of-the-art methods, achieving an average accuracy of 81.3\% on the class-balanced ICLR dataset. Beyond accuracy, we provide a confidence-based stratification analysis to assess practical utility. We find that the model's high-confidence predictions correlate strongly with correctness, achieving 94.6\% precision in the highest-confidence tier covering a substantial fraction of decisions. These results suggest that \open can reliably identify strong and weak submissions and reduce reviewer workload by focusing human effort on ambiguous submissions. \textcolor{red}{We emphasize that this is not a replacement for peer review, but evidence that practical AI-assisted triage is within reach.}
\end{abstract}

\section{Introduction}

\begin{figure}[t!]
    \centering
    \IfFileExists{figures/teaser.png}{\includegraphics[width=0.8\columnwidth]{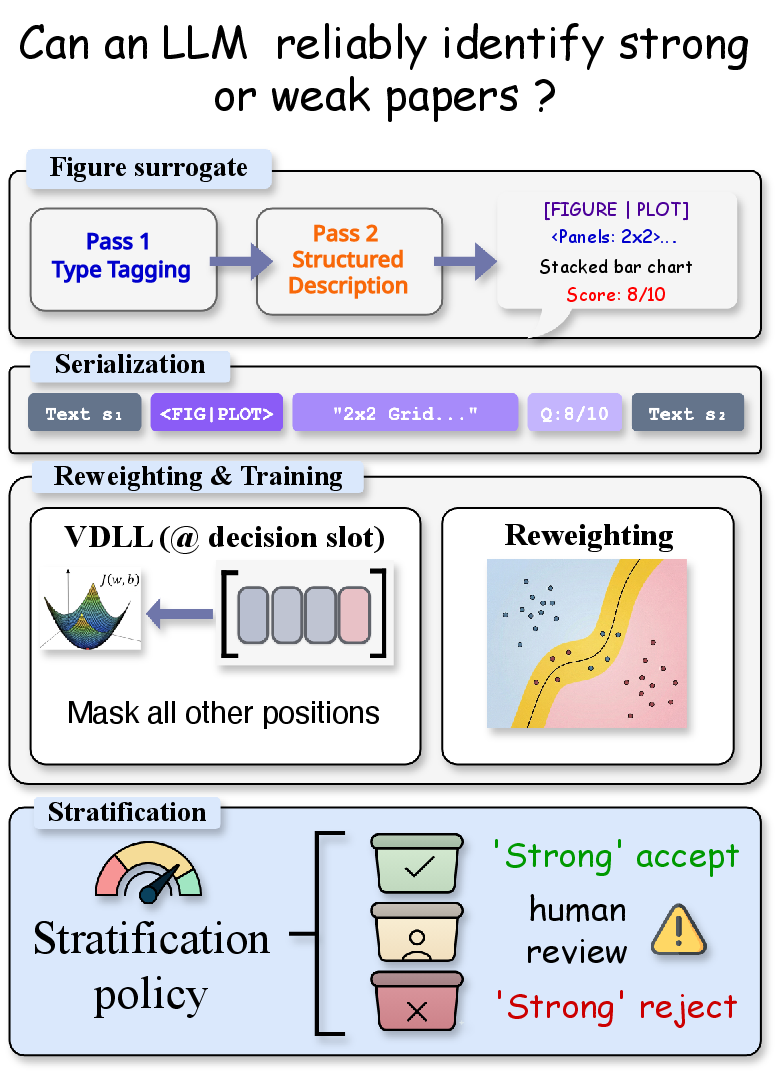}}{\includegraphics[width=0.8\columnwidth]{figures/teaser.pdf}}
    \caption{PaperPred overview. We distill figures into text surrogates, interleave them with the paper text, train a decision-token accept/reject predictor (VDLL with reweighting), then use confidence to triage high-confidence accepts/rejects vs. cases needing thorough human review. }
    \vspace{-5pt}
    \label{fig:teaser}
\end{figure}

The peer-review process at premier AI venues has become increasingly unsustainable as the number of submissions to top-tier AI conferences grows at an unprecedented pace, now regularly exceeding ten thousand submissions per venue~\citep{kousha2024artificial,yang2025position,longpre2025bridging,darrin-etal-2024-glimpse,kumar-etal-2023-reviewers}. This scale places significant stress on program committees and reviewers, leading to heavier workloads, expertise mismatches, and variability in review quality and consistency~\citep{nips2022experiments,beygelzimer2023has,kim2025position,schaeffer2025position,jin-etal-2024-agentreview,laskar-etal-2024-systematic}. Such pressures exacerbate concerns about reliability and decision fairness, echoing broader findings in scientometric research on peer review sustainability~\citep{aczel2025present_future,kumar-etal-2023-reviewers}.

Recent work has explored AI-assisted reviewing primarily through large language models (LLMs) generated summaries, reviews, and meta-reviews~\citep{sukpanichnant2024peerarg,ye2024we,shin2025mind}. Yet an important practical question remains underexplored: can LLM-based systems approximate the final accept/reject judgment directly from paper content? If so, to what extent could such systems help identify the top accepts and rejects, allowing human attention to focus on a smaller set of borderline submissions?

Motivated by these challenges, we propose \open, an LLM-based generative\footnote{We adopt generative models due to their state-of-the-art capacity for knowledge representation and reasoning.} acceptance predictor trained as a binary classifier. A central challenge is that papers are inherently multimodal and figures often contain key signal for the acceptance. However, current VLMs struggle with processing long text and fine-grained reasoning over technical documents~\citep{liu2023visual,li2023blip,zhang2025scimage}. 
To this end, we introduce \emph{Interleaved Figure-Text Serialization} (IFTS): we distill each figure into a structured textual surrogate and interleave them back dynamically. This approach preserves local text-figure associations while enabling long-context reasoning (Fig.~\ref{fig:teaser}).
Secondly, conference decisions are thresholded binary outcomes of latent (and noisy) quality scores, making borderline papers inherently ambiguous. This ambiguity introduces label noise where the decision Boundary matters most. 
To address this issue, we analyse borderline cases and introduce \emph{Acceptance Borderline Reweighting} (ABR), a lightweight instance reweighting scheme that emphasizes borderline samples during training, sharpening discrimination in the most brittle region while keeping the training interface unchanged. 
We adopt prompt-based fine-tuning~\citep{shi2023dont} together with a task-specific objective, \emph{Vocabulary-Decoupled Label Loss} (VDLL)~\citep{tam-etal-2021-improving}. Combined with IFTS and ABR, this yields an efficient and scalable pipeline for learning accept/reject predictors from large collections of submissions.

Beyond classification accuracy, we further improve practical utility via \emph{confidence-based stratification}: high-confidence predictions are treated as “obvious” accepts/rejects, while low-confidence cases are routed to human reviewers. 
Our best model achieves \textbf{81.3\%} average accuracy on a class-balanced ICLR dataset, a \textbf{12.3$\uparrow$} point improvement over a fine-tuned Qwen3 baseline. The model also remains robust under distribution shift, reaching \textbf{70.5\%} accuracy on a class-balanced NeurIPS test set and \textbf{83.6\%} on the original (imbalanced) ICLR 2025 distribution. Finally, our confidence-stratified analysis reveals reliable predictions on both upper and lower ends: the top 50\% most confident predictions achieve up to \textbf{94.6\%} precision, enabling practical triage of clear accept/reject decisions while routing borderline cases to human review.

In summary, our contributions are:
\begin{compactitem}
    \item We develop \open to directly predict conference accept/reject outcomes, opening up a new direction for AI-assistant reviewing system.
    \item We propose IFTS, a practical multimodal-to-text distillation and interleaving strategy that injects figure evidence into long-context text-only LLM reasoning.
    \item We introduce VDLL for decision-token supervision and ABR motivated by flip-rate analysis to better learn from noisy borderline cases.
    \item We propose confidence-based stratification to operationalize model outputs, enabling reliable triage of clearly accepts/rejects, with practical implication of identifying cases requiring human judgment.
\end{compactitem}

\begin{figure*}[t!]
    \centering
    \includegraphics[width=\linewidth]{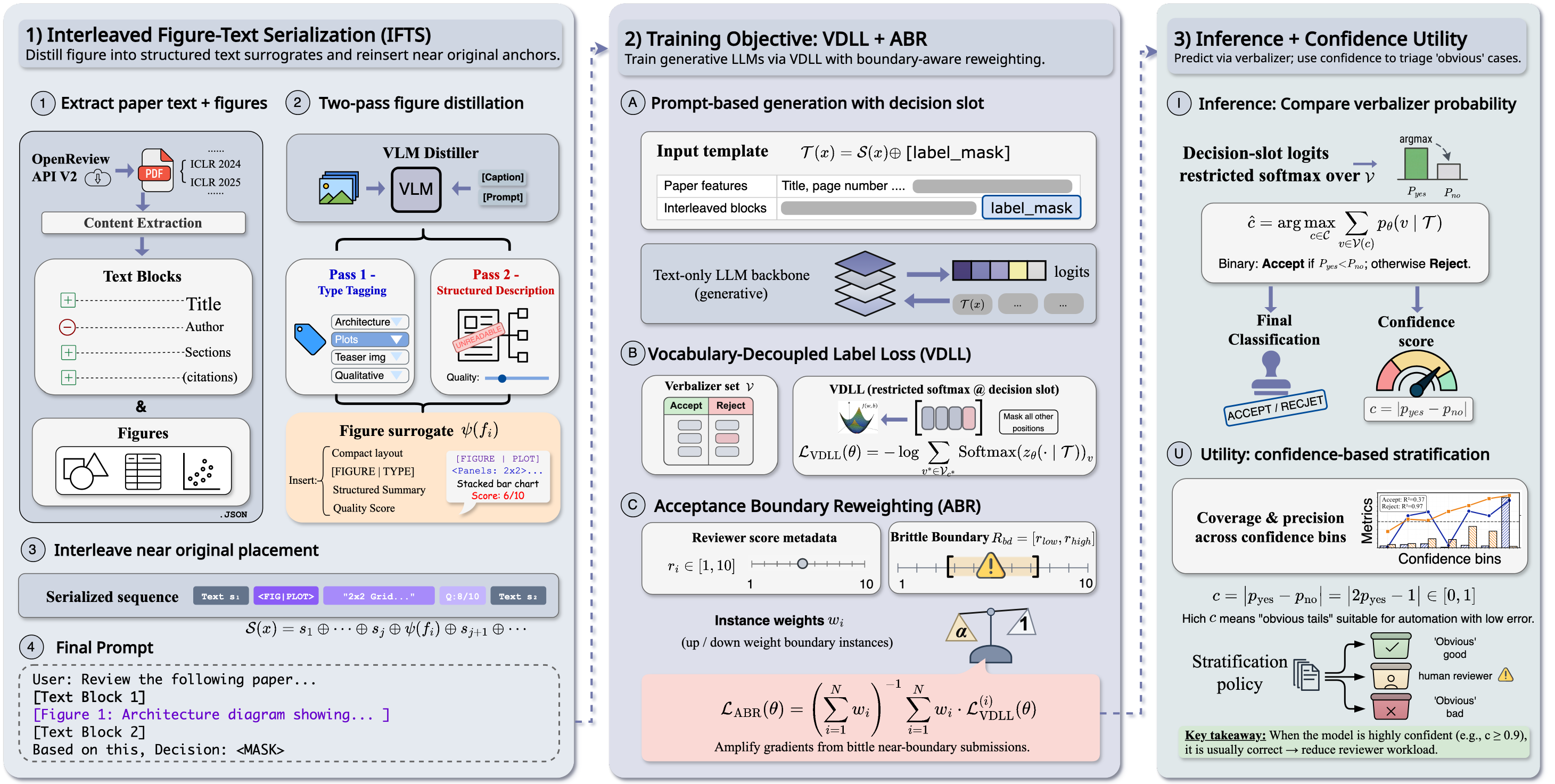}
    \caption{Overview of the \open framework. The pipeline consists of three stages:
    (1) IFTS distills figures into structured text surrogates and interleaves them with the manuscript text;
    (2) VDLL+ ABR focuses learning on brittle borderline cases; and
    (3) confidence-based stratification separates clear accept/reject submissions from those requiring human review.}
    \label{fig:method_architecture}
\end{figure*}

\section{Related Work}
\paragraph{Peer Review Analysis.}
Peer review in fast-moving areas (e.g., AI) is increasingly strained by reviewer overload and quality decline~\citep{chen2025position,darrin-etal-2024-glimpse,jin-etal-2024-agentreview,kumar-etal-2024-quis, kim2025position,darrin-etal-2024-glimpse,jin-etal-2024-agentreview,kumar-etal-2024-quis}. Although LLMs are being explored as reviewers, evidence for safe deployment is mixed: they can separate stronger from weaker papers yet show substantial bias, and concerns remain about factual and logical reliability~\citep{pataranutaporn2025can, ye2024we,laskar-etal-2024-systematic,du-etal-2024-llms,laskar-etal-2024-systematic,du-etal-2024-llms}. Targeted evaluations further show LLM ``blind spots,'' frequently missing key methodological and statistical issues as well as argument-level inconsistencies~\citep{shin2025mind,de-wynter-2025-awes}. Proposed mitigations include structured argumentation in reviews and debate/graph-based reasoning over reviewer--author exchanges~\citep{sukpanichnant2024peerarg, taechoyotin2025remorautomatedpeerreview}. At the same time, AI assistance may introduce an ``AI review lottery'' that inflates scores and hides weaknesses~\citep{latona2024aireviewlotterywidespread}. These findings motivate broader process reforms such as transparency, reviewer incentives, dedicated critique tracks, and lessons from OpenReview-style workflows~\citep{yang2025position, ye2024we, schaeffer2025position, wang2023have}.

\paragraph{Paper Quality Modeling.}
LLMs have also accelerated work on modeling scholarly quality for evaluation, revision, and generation. On evaluation, methods include domain-aware retrieval with latent reasoning, verifiable claim/factuality scoring, and integrity-oriented signals such as retraction prediction~\citep{zheng2025navigatingpaperfloodadvancing, song2024veriscoreevaluatingfactualityverifiable, yang2025llms}. For improvement and synthesis, research spans human--AI collaborative revision and fully automated generation guided by explicit rubrics~\citep{DBLP:journals/corr/abs-2407-19098, dong2022survey, schneider2025generative}. In classification, LLMs shift from task-specific fine-tuning toward prompt-based few-shot formulations (e.g., cloze-style prompts), with gains from continued pretraining~\citep{schick-schutze-2021-exploiting, chen2022revisiting}; however, miscalibration and domain/task sensitivity persist~\citep{zhao2021calibrate, ruan-etal-2024-large}. Hybrid approaches combine semantic signals with citation structure, and newer paradigms cast assessment as generation or multi-agent workflows (e.g., section-writing benchmarks and reproduction agents)~\citep{zhao2022utilizing, garg2025letsusechatgptwrite, miao2025paper2agentreimaginingresearchpapers}.

\section{Methodology}
\label{sec:methodology}

We formulate paper acceptance prediction as a binary classification problem. Since modern LLM are generative, we cast classification as prompt-based generation promblem~\cite{ruan-etal-2024-large,schick-schutze-2021-exploiting,shi2023dont}. Specifically, we use an instructive template $\mathcal{T}$ that presents a paper’s textual and visual features and prompts the model to generate a classification decision token. See App.~\ref{sec:app_prompt_template} for the prompt detail.

Because papers are inherently multimodal and figures and their placement provide critical information, we first propose \textbf{Interleaved Figure-Text Serialization} (Sec.~\ref{sec:ifts}) to fuse the text and image features effectively. Specifically, it distills each figure into a structured textual surrogate and interleaves it to preserve visible primitives, structure associations, and layout cues. The second challenge is that acceptance labels (i.e. accept/reject) are thresholded binary outcomes of latent scores, which makes near-Borderline cases ambiguous and noisy. To better handle ambiguous prediction, we introduce \textbf{Vocabulary-Decoupled Loss with Acceptance Borderline Reweighting}, which combines generative decision-token supervision with instance reweighting to emphasize the learning of borderline samples. 

\subsection{Interleaved Figure-Text Serialization}\label{sec:ifts}
Figures often convey core evidence that strongly influences acceptance decisions (e.g., method pipelines, main results, qualitative comparisons), while text alone may be insufficient. However, directly adopting VLMs for paper acceptance prediction faces two practical obstacles: (1) \emph{limited long-context reasoning and modeling}, as current mainstream VLM backbones underperform text-only LLMs on long, technical manuscripts; and (2) \emph{heterogeneous visual signals}, since scientific figures vary widely (teasers, architectures, plots, qualitative examples), making uniform and robust evaluation challenging. To address these issues, we propose \textbf{Interleaved Figure-Text Serialization (IFTS)}, which distills each figure into a structured textual surrogate and \emph{interleaves} it back into the paper text to preserve rich visual details for comprehension and local text-figure associations.

\subsubsection{Figure distillation}
We compress each figure into a structured textual surrogate using a two-pass VLM procedure. 

\paragraph{(1) Type tagging} For each extracted figure, the VLM outputs exactly one label from a closed set:
\begin{quote}
    \small\texttt{1.Teaser Image, 2.Architecture Diagram, 3.Plots/Charts, 4.Qualitative Examples, 5.Other}
\end{quote}

\paragraph{(2) Structured description} 
For each figure type, we generate a faithful, type-aware, and layout-centric summary using Qwen3-VL, which is designed to capture: (i) the panel/subplot structure and their spatial arrangement; (ii) the set of visible primitives (e.g., lines, bars, points, images, annotations, and text blocks); (iii) an explicit \texttt{unreadable} tag whenever fine-grained text or visual details are ambiguous or cannot be reliably interpreted; and (iv) a strict 1-10 figure quality score as a coarse proxy for presentation clarity.
Examples of the structured descriptions for different figure types are provided in App.~\ref{app:fig-distill}.
In doing so, we convert visual features to text, thereby compensating for VLM limitations in long-document understanding and fine-grained visual interpretation. 

\subsubsection{Interleaved serialization}
We then \emph{interleave} each figure surrogate back into the manuscript near its original placement, preserving local text-figure associations.
Let the paper be segmented into ordered text blocks $\{s_j\}$, 
IFTS constructs the final sequence by inserting a tagged figure block $\psi(f_i)$:
\begin{equation} 
    \begin{aligned} 
\mathcal{S}(x)= s_1 \oplus \cdots \oplus s_{j} \oplus \psi(f_i) \oplus s_{j+1} \oplus \cdots
    \end{aligned} 
\end{equation} 
where $f_i$ is the structured textual surrogate.
In practice, $\psi(\cdot)$ uses lightweight markup (e.g., \texttt{[FIGURE|TYPE]}) to make boundaries explicit.\footnote{Figures classified as \textit{Other} are skipped or only minimally serialized to 
avoid spending context budget for low-signal visuals.}

\subsection{Training Objective
}
This section describes how we train generative LLM backbones to predict acceptance via decision-token generation. We first introduce a verbalizer-based training objective, Vocabulary Decoupled Label Loss (VDLL), which supervises only the decision token. Finally, we assign higher training weight to near-threshold papers to sharpen the model’s discrimination around the decision Borderline, a strategy we refer to as Acceptance Borderline Reweighting (ABR) in Figure~\ref{fig:method_architecture}.

\paragraph{Input Settings}
Each paper instance is $x=\big(x^{(\mathrm{text})},x^{(\mathrm{figure})}\big)$, where $x^{(\mathrm{text})}$ is the anonymized body text and $x^{(\mathrm{figure})}$ are extracted figures (App.~\ref{app:data_collection}). Using IFTS (Sec.~\ref{sec:ifts}), we distill each figure into a structured textual surrogate and interleave these surrogates back into the manuscript, yielding a single serialized sequence $\mathcal{S}(x)$. We then apply an instruction prompt template $\phi(\cdot)$:
\begin{equation} 
    \begin{aligned} 
        \mathcal{T}(x)&=\phi~\!\big(\mathcal{S}(x^{\mathrm{text}} \oplus x^{\mathrm{figure}})\big) \oplus [\mathrm{decision}]\\ 
    \end{aligned} 
\end{equation} 
where $\phi$ is the prompt template. The template example is provided in App.~\ref{sec:app_prompt_template}.
We then append a designated decision position and generate only at this position.

\subsubsection{Vocabulary Decoupled Label Loss} \label{sec:model_training_objective}

Given an input $\mathcal{T}$ and its corresponding ground-truth label $c^*$, we apply supervision \emph{only} at the decision position, masking all other positions. Following ADAPET~\citep{tam-etal-2021-improving}, we define the Vocabulary Decoupled Label Loss.
Let \(z_{\theta}(t\mid \mathcal{T})\) denote candidate labels logits at the decision token $t$, we then define the (3) \emph{vocabulary restricted softmax} and (4) training objective as:
\begin{equation}
p_{\theta}(v \mid \mathcal{T})
=\mathrm{Softmax}\!\left(z_{\theta}(\cdot \mid \mathcal{T})\right)_{v}
\quad v\in\mathcal{V}.
\end{equation}
\begin{equation}\mathcal{L}_{\mathrm{VDLL}}(\theta)
= -\log \sum_{v^*\in\mathcal{V}_{c^*}} p_{\theta}( v^* \mid \mathcal{T}),
\end{equation}

\subsubsection{Learning Borderline} \label{sec:abr}
The VDLL objective in Eq.~(4) applies supervision only at the decision token, which makes it well-suited for prompt-based accept/reject prediction. However, conference decisions are inherently thresholded outcomes of a continuous notion of paper quality. As a result, borderline papers are difficult to predict and introduce noise like signals into the training process. 
This section explains how we address this.
\begin{figure}[t]
    \centering
    \includegraphics[width=\linewidth]{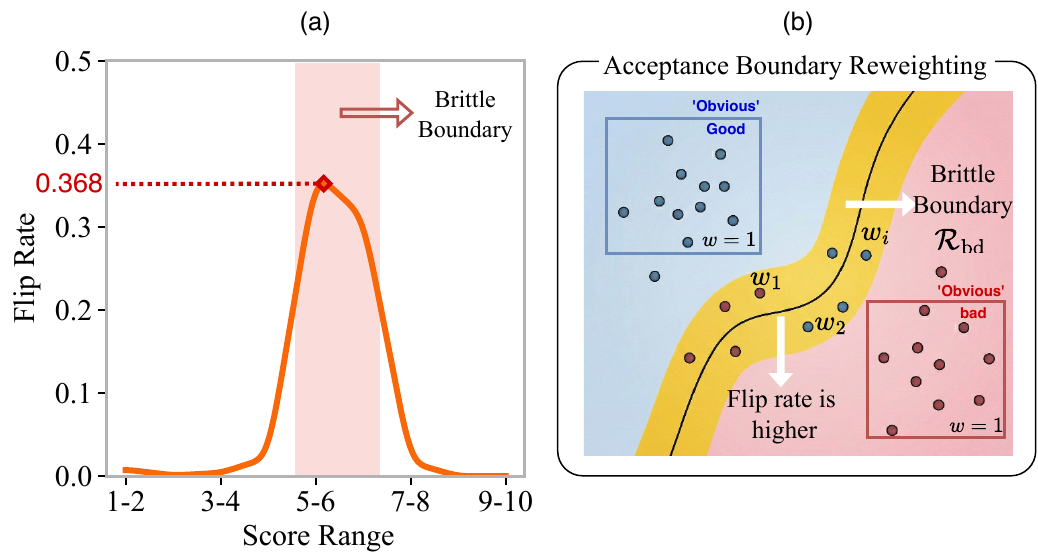}
    \caption{(a) Decision flip rate across reviewer-score bins. The flip rate peaks near the accept/reject threshold, indicating higher label instability. (b) we use ABR to reweight instances whose scores fall within a borderline band $\mathcal{R}_{\mathrm{bd}}$ using $w_i$ to focus learning on the most brittle region.}
    \label{fig:flip_abr}
\end{figure}

\paragraph{Borderline Brittleness (A Flip-rate View).}
Let $r_i \in [1,10]$ denote the average reviewer score for paper $i$ from metadata. We observe higher decision instability for papers near the accept/reject threshold: these papers, with similar scores, are more likely to end up with different final outcomes (accept vs.\ reject). We refer to this phenomenon as \emph{Borderline Brittleness}.
To quantify it, we compute an empirical \emph{flip rate} across reviewer-score bins (Figure~\ref{fig:flip_abr}a).
Concretely, flip rate is the fraction of papers whose decision disagrees with the threshold rule induced by the average accept-score threshold\footnote{The threshold score is set as 6.43, i.e., the average acceptance score in ICLR 2025}: papers with $r_i$ above the threshold but rejected, plus papers with $r_i$ below the threshold but accepted.
As shown, the flip rate peaks near the threshold, reaching $0.368$ in the $[5,6]$ bin, indicating the greatest label instability in the borderline region. 

\paragraph{Reweighting VDLL.}
To encourage the model to better fit these Borderline-region samples, we apply a lightweight instance reweighting scheme that rescales the per-example VDLL loss. Specifically, we define a Borderline score band
$\mathcal{R}_{\mathrm{bd}}=[r_{\mathrm{low}}, r_{\mathrm{high}}]$ and assign each training instance a weight. The default Borderline band $\mathcal{R}_{\mathrm{bd}}$ is $[5.0,6.0]$ where the flip rate peaks.
\begin{equation}
w_i=\begin{cases}
\alpha, & r_i \in \mathcal{R}_{\mathrm{bd}},\\
1, & \text{otherwise},
\end{cases}
\qquad \alpha\neq 1.
\end{equation}
We then optimize the weighted objective:
\begin{equation}
\mathcal{L}_{\mathrm{ABR}}(\theta)
=\left(\sum_{i=1}^{N} w_i\right)^{-1}\sum_{i=1}^{N} w_i \cdot \mathcal{L}_{\mathrm{VDLL}}^{(i)}(\theta),
\end{equation}
where $\mathcal{L}_{\mathrm{VDLL}}^{(i)}$ is computed exactly as in Eq.~(4) using the decision-token logits restricted to the verbalizer set $\mathcal{V}$.
Intuitively, ABR amplifies gradients from brittle Borderline samples, improving robustness around the decision threshold while keeping the same training interface as VDLL. We discussed in the App.~\ref{app:abr} how different reweighting strategies affect the results.


\subsection{Inference Mechanism}
At inference time, we predict the class by comparing the \emph{logit-based} scores of all verbalizer candidates at the decision position.
We first obtain the token-level logits for all verbalizer candidates, $v \in \mathcal{V}$.
The final prediction $\hat{c}$ is obtained by selecting the class  $c$ with a higher probability mass summed over its verbalizers:
\begin{equation}
\hat{c} = \arg\max_{c\in\mathcal{C}} \sum_{v \in \mathcal{V}(c)} p_{\theta}\!\left(v \mid \mathcal{T}\right),
\end{equation}
where $\mathcal{V}(c)\subseteq \mathcal{V}$ denotes the set of verbalizer tokens associated with class $c$.
In the binary case, this corresponds to predicting \texttt{Accept} if $p_{\theta}^\texttt{yes}>p_{\theta}^\texttt{no}$ and \texttt{Reject} otherwise.
Finally, we report a binary decision $b(\hat{c}) \in \{1,0\}$.

\section{Experiment Results}
\label{sec:experiments}

\begin{table*}[t]
  \centering

  \begingroup
  \setlength{\aboverulesep}{0pt}
  \setlength{\belowrulesep}{0pt}
  \setlength{\cmidrulesep}{0pt}

  \newcommand{\AvgWithDiff}[2]{#1\textsuperscript{\textcolor{blue}{\scriptsize #2}}}

  \renewcommand{\arraystretch}{1.2}
  \resizebox{\textwidth}{!}{%
    \begin{tabular}{@{}>{\raggedright\arraybackslash}p{2.1cm}V >{\centering\arraybackslash}p{0.8cm}V*{1}{M V M M M}V*{1}{M V M M M}V*{1}{M V M M M}V*{1}{M V M M M}V >{\centering\arraybackslash}p{1.5cm}@{}}
        \toprule
        \multirow{2}{*}{\makecell{\rule{0pt}{2.5ex}\text{Model}}}
        & \multirow{2}{*}{\makecell{\rule{0pt}{2.5ex}\text{Size}}}
        & \multicolumn{4}{c}{\small \textbf{\textsc{LLM}}}
        & \multicolumn{4}{c}{\small \textbf{\textsc{CV}}}
        & \multicolumn{4}{c}{\small \textbf{\textsc{RL}}}
        & \multicolumn{4}{cV}{\small \textbf{\textsc{Theory}}}
        & \multirow{2}{*}{\makecell{\rule{0pt}{2.5ex}\small\textbf{\textit{Avg.}}}} \\
        \cmidrule(lr){3-6}\cmidrule(lr){7-10}\cmidrule(lr){11-14}\cmidrule(lr){15-18}
        & &
        {\small\textsc{Acc}} & {\small\textsc{Mac-P}} & {\small\textsc{Mac-R}} & {\small\textsc{F1}}
        & {\small\textsc{Acc}} & {\small\textsc{Mac-P}} & {\small\textsc{Mac-R}} & {\small\textsc{F1}}
        & {\small\textsc{Acc}} & {\small\textsc{Mac-P}} & {\small\textsc{Mac-R}} & {\small\textsc{F1}}
        & {\small\textsc{Acc}} & {\small\textsc{Mac-P}} & {\small\textsc{Mac-R}} & {\small\textsc{F1}}
        & \\

        \midrule

        \rowcolor{blue!10}
        \multicolumn{19}{c}{\textit{PaperPred}} \\
        \midrule
        \multirow{2}{*}{\raisebox{0.55ex}{\(\llcorner\)}~IFTS} & 4B & 77.4 & 77.9 & 77.4 & 77.3 & 78.1 & 78.3 & 78.9 & 78.2 & 77.6 & 77.4 & 77.2 & 77.2 & 78.8 & 78.2 & 78.7 & 78.2 & \AvgWithDiff{78.0}{+10.7} \\
                                                           & 8B & 79.6 & \underline{80.2} & 79.2 & 79.0 & 79.6 & 79.0 & 79.0 & 79.1 & 78.6 & \underline{78.4} & \underline{78.6} & \underline{78.5} & \textbf{80.9} & \underline{80.6} & \underline{80.5} & \textbf{80.5} & \AvgWithDiff{79.7}{+10.7} \\
        \midrule
                                                           & 4B & 79.6 & 79.8 & 79.5 & 79.6 & 80.6 & 80.5 & \underline{80.9} & 80.5 & 77.6 & 77.2 & 77.2 & 77.4 & 78.5 & 78.7 & 78.2 & 78.7 & \AvgWithDiff{79.1}{+11.8} \\
        \raisebox{0.55ex}{\(\llcorner\)}IFTS+ABR          & 8B & \underline{80.0} & \underline{80.2} & \underline{80.0} & \underline{79.9} & \underline{80.9} & \underline{81.0} & 80.6 & \textbf{81.5} & \underline{78.7} & \underline{78.4} & 77.9 & 78.4 & \underline{80.2} & \textbf{80.9} & 80.1 & \textbf{80.5} & \AvgWithDiff{\underline{80.0}}{+11.0} \\
                                                           & 14B & \textbf{81.8} & \textbf{81.7} & \textbf{81.2} & \textbf{81.1} & \textbf{82.5} & \textbf{82.6} & \textbf{82.5} & \underline{81.2} & \textbf{80.8} & \textbf{80.1} & \textbf{80.2} & \textbf{80.0} & 80.1 & 80.2 & \textbf{80.6} & \underline{80.4} & \AvgWithDiff{\textbf{81.3}}{+12.3} \\

        \midrule

        \rowcolor{lightgray!100}
        \multicolumn{19}{c}{\textit{Baselines}} \\
        \midrule
        Gemma-3 & 4B & 61.9 & 60.5 & 60.3 & 60.3 & 56.5 & 56.4 & 56.3 & 56.2 & 55.7 & 57.5 & 55.6 & 52.7 & 55.9 & 55.9 & 55.9 & 55.8 & 57.5 \\
        
        \midrule
        \multirow{1}{*}{Qwen2.5-VL}  & 3B & 62.5 & 78.2 & 61.6 & 55.5 & 57.5 & 75.6 & 59.4 & 50.6 & 52.6 & 75.5 & 53.1 & 39.6 & 61.5 & 62.6 & 60.5 & 59.3 & 58.5 \\

        \midrule
        \multirow{2}{*}{Qwen3-VL}  & 4B & 65.0 & 51.7 & 30.5 & 38.3 & 63.1 & 48.9 & 79.4 & 60.5 & 60.0 & 41.1 & 49.4 & 44.8 & 66.2 & 48.9 & 41.7 & 45.0 & 63.6 \\
                     
                                   & 8B & 68.2 & 65.2 & 54.4 & 64.7 & 63.1 & 63.5 & 64.0 & 59.9 & 59.6 & 55.4 & 55.7 & 55.5 & 67.2 & 62.5 & 62.0 & 62.2 & 64.5 \\
        \midrule
        \multirow{2}{*}{Qwen3} & 4B & 68.8 & 69.1 & 68.8 & 68.6 & 71.0 & 71.0 & 71.1 & 71.0 & 64.3 & 64.7 & 64.3 & 64.9 & 65.1 & 64.5 & 65.9 & 65.9 & \underline{67.3} \\
        
        & 8B & 69.7 & 69.9 & 69.8 & 69.7 & 72.5 & 73.2 & 72.6 & 72.4 & 68.6 & 68.3 & 67.6 & 68.5 & 65.2 & 65.9 & 65.2 & 65.0 & \textbf{69.0} \\
        \bottomrule
    \end{tabular}%
    }
  \vspace{0.5ex}
  \begin{minipage}{\textwidth}
    \footnotesize
    \raggedright
    \textbf{Bold} indicates the best result in each column; \underline{underlined} indicates the second-best. The \textcolor{blue}{blue} superscript in the \textit{Avg.} column shows the absolute improvement over the corresponding Qwen3 baseline.
  \end{minipage}
  \endgroup
  \caption{Results on the class-balanced dataset (50/50) across four subdomains (LLM, CV, RL, Theory). We report Accuracy (Acc), macro-Precision (Mac-P), macro-Recall (Mac-R), and F1. \open is evaluated with two variants: \texttt{IFTS} and \texttt{IFTS+ABR} which use continued pre-training by default. Baseline models are supervised fine-tuned from their original checkpoints. All \open runs use \texttt{Qwen3} as the backbone. \textit{Avg.} denotes the mean of the four subdomain Acc values.}
  \label{tab:extended-balanced}
\end{table*}
\begin{table}[t]
\centering
\small
\resizebox{\columnwidth}{!}{%
\begin{tabular}{l@{\hskip 6pt\vrule\hskip 6pt} c@{\hskip 6pt\vrule\hskip 6pt}cccc@{\hskip 6pt\vrule\hskip 6pt}c}
\toprule
Model & Size & LLM & CV & RL & Theory & Overall \\
\midrule
\rowcolor{lightgray!100}
\multicolumn{7}{c}{\textit{Balanced NeurIPS (OOD)}} \\
\midrule
\open & 4B & 72.4 & 71.1 & 63.5 & 60.8 & 69.4 \\
\open & 8B & 72.3 & 74.2 & 60.1 & 62.9 & 70.5 \\
\midrule
\rowcolor{lightgray!100}
\multicolumn{7}{c}{\textit{Original ICLR 2025 (In-Domain)}} \\

\midrule
DeepReviewer & 14B & -- & -- & -- & -- & 68.8 \\
\midrule
CycleReviewer & 8B & -- & -- & -- & -- & 67.8 \\
CycleReviewer & 70B & -- & -- & -- & -- & 67.8 \\
CycleReviewer & 123B & -- & -- & -- & -- & 72.4 \\

\midrule
\rowcolor{blue!10}
\open & 4B & 83.4 & 84.1 & 83.5 & 80.8 & \underline{83.0} \\
\rowcolor{blue!10}
\open & 8B & 84.7 & 84.2 & 83.5 & 81.9 & \textbf{83.6} \\

\bottomrule
\end{tabular}%
}
\caption{Accuracy (\%) on (i) the class-balanced NeurIPS OOD test set and (ii) the ICLR 2025 in-domain test set with the original imbalanced (approximately 30/70) class distribution. DeepReviewer~\citep{zhu-etal-2025-deepreview} and CycleReviewer~\citep{wengcycleresearcher} results are taken from their publications, but subdomain results are not reported for either model. Our \open models outperform prior state-of-the-art methods by a large margin.}
\label{tab:ood_and_in_domain}
\end{table}

\subsection{Data Collection and Pre-processing}
We collect all ICLR 2025 and 2024 submissions and their corresponding final decisions (\textit{accepted} or \textit{rejected}) via the \openreview{} \texttt{API-V2}. 
We further partition the papers into four main subfields based on title keywords: Large Language Models (LLM), Computer Vision (CV), Reinforcement Learning (RL), and Theory. Papers that do not fall into these categories are left for future work. The ICLR dataset is naturally imbalanced, with a near 30/70 accepted-to-rejected split. To encourage the model to learn useful signals rather than exploit label imbalance, we construct a balanced, domain-specific sets by combining and enforcing a 50/50 split. Tab.~\ref{tab:dataset_distribution} summarizes the differences. More implementation details are provided in App.~\ref{app:data_collection}.

\subsection{Models and Inputs}
\label{sec:models_inputs}

All \open variants are built upon \texttt{Qwen3} as the backbone architectures for acceptance prediction. In addition, we consider several LLMs and VLMs as baseline models for comparison.
Text-only baselines are instantiated using \texttt{Qwen3-4B} and \texttt{Qwen3-8B}. Vision--language baselines include \texttt{Gemma-3} and models from the \texttt{Qwen-VL} family, which directly take both textual content and figures as input. We also compare against fine-tuned methods such as DeepReviewer~\citep{zhu-etal-2025-deepreview}, a multi-stage fine-tuning framework, and CycleReviewer~\citep{wengcycleresearcher}, a reinforcement learning based method.

To incorporate visual information without relying on end-to-end VLMs at inference time, \open uses \texttt{Qwen3-VL} as a visual distillation module to preprocess figures by generating structured natural-language descriptions.
The remaining input consists of the full anonymized manuscript, including the title, body text, and mathematical formulas. Technical details of the document serialization process are provided in Sec.~\ref{sec:ifts}.


The resulting serialized document is used as input to the \texttt{Qwen3} text-only backbone for both training and inference. This design enables the model to reason over visual evidence through natural language representations, while maintaining the efficiency and stability of a text-only architecture. Unless otherwise specified, all \open models are trained using continual pre-training as the default adaptation strategy prior to task-specific fine-tuning (details included in App.~\ref{sec:app_cpt}). 

\subsection{Results}
\label{sec:results}

Table~\ref{tab:extended-balanced} reports the main results on the balanced dataset across four subdomains. Overall, \open with IFTS consistently outperforms both text-only (no figure surrogate) and VLMs baselines of comparable size. The best-performing configuration, IFTS+ABR (14B), achieves 81.3\% average accuracy, representing a 12.3\% absolute improvement over the corresponding \texttt{Qwen3-8B} baseline. Improvements are consistent across all evaluation metrics.

Among VLMs, \texttt{Qwen-VL} consistently outperforms \texttt{Gemma-3} across all subdomains, with an average accuracy gap of over 4.7\%. Performance also increases with model size for text-only baselines, as \texttt{Qwen3} improves from 67.3\% (4B) to 69.0\% (8B).
This suggests that strong long-context language modeling capacity is critical. 
However, even the strongest text-only baseline remains substantially below \open.

Comparing IFTS models with text-only baselines shows that incorporating visual information leads to substantial gains across all four subdomains. This indicates that figures provide complementary evidence for acceptance prediction when integrated in a text-compatible manner.
Adding ABR further improves performance over IFTS alone, with particularly notable gains in the CV subdomain, yielding a 1.3\% accuracy improvement for the 8B model. This supports our hypothesis in Sec.~\ref{sec:abr} that emphasizing borderline cases during training helps the model better discriminate near the acceptance threshold.

Notably, direct VLM baselines perform substantially worse than text-only modelswith several configurations approaching random guessing (50\%). This suggests that naively applying vision language models may be ineffective, and highlights the advantage of our text-based visual distillation approach.

\subsection{Generalization and Robustness}
To assess robustness of \open, we conduct two additional evaluations: first, an out-of-distribution (OOD) evaluation on NeurIPS submissions,\footnote{Due to fewer NeurIPS rejected papers are publicly accessible, we construct a class-balanced (50/50) dataset with 904 total samples.} where models are trained on the ICLR balanced dataset and then tested on the NeurIPS dataset; Second, an in-domain performance under the original imbalanced ICLR 2025 label distribution
. All other experimental settings remain the same as in Sec.~\ref{sec:models_inputs}. Tab.~\ref{tab:ood_and_in_domain} summarizes both evaluations.

\section{Utility Analysis for Recognizing Strong Accept/Reject Papers}
\label{sec:utility-obvious}

Sec.~\ref {sec:experiments} adopts a default acceptance threshold using score( \texttt{yes} ) > score( \texttt{no} ), though this can be tuned in practical workflows. In practice, if the model can confidently triage “clearly strong” and “clearly weak” submissions, it can reduce reviewer workload and discourage authors from making low-quality submissions. This section provides a \emph{confidence-based stratification} to accommodate this need. 

\begin{figure*}[t]
    \centering
    \includegraphics[width=.95\textwidth]{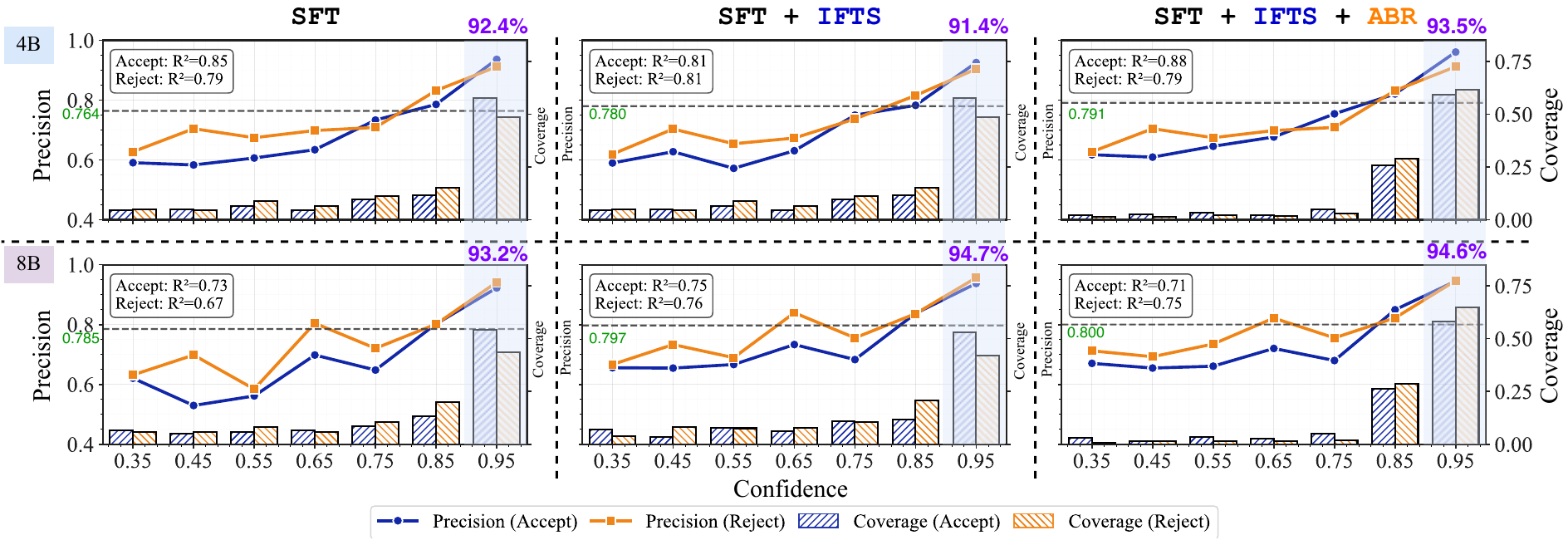}
    \caption{Coverage and precision across confidence bins for \textsc{accept} and \textsc{reject} predictions for \open 4B and 8B models (three variants each). Each panel reports the coefficient of determination ($R^2$) from a least-squares fit of precision versus confidence. The \textcolor{violet}{violet} numbers indicates the model’s predictions with confidence $c>0.9$. Confidence bins are represented by their midpoints (e.g., 0.95 for $[0.9,1.0]$).}
    \label{fig:confidence}
\end{figure*}

\subsection{Confidence-based Stratification}
\label{subsec:confidence}

\paragraph{Decision confidence.}
At the designated decision position (cf.\S\ref{sec:methodology}), we define $p$ as the softmax-normalized probability assigned to a class, accept or reject, when considering only these two logits. 
Then we define a scalar \emph{confidence} $c$ with $c\approx 0$ indicates indecision ($\approx 0.5/0.5$) and $c\approx 1$ indicates near-certainty. Formally,
\begin{equation}
c = \big|p_{\text{yes}}-p_{\text{no}}\big| = \big|2p_{\text{yes}}-1\big| \in [0,1]
\end{equation}

\paragraph{The coverage metric.}
Next, we define \emph{coverage} as the fraction of a class's falling within a given confidence bin.
Predictions are partitioned into disjoint bins $B_k$ (e.g., $[0.0,0.1),\ldots,[0.9,1.0]$). For a set $\mathcal{S}$ of examples, the \emph{coverage} of bin $B_k$ is:
\begin{equation}
\small
\mathrm{Cov}(B_k;\mathcal{S})
=\frac{1}{|\mathcal{S}|}\sum_{i\in\mathcal{S}} 1\{c_i\in B_k\}
=\frac{\big|\{\,i\in \mathcal{S}\,:\, c_i\in B_k\,\}\big|}{|\mathcal{S}|}.
\end{equation}
$c_i\in[0,1]$ is confidence value of $i$. Using these definition together with precision per class, we then examine how reliability scales with the model’s self-reported certainty.

\subsection{Stratified Results and Observations}
\label{subsec:stratified}
We analyze three variants of \open-4B and \open-8B with each trained on the balanced ICLR datasets. Fig.~\ref{fig:confidence} plotting the coverage and precision for both predicted classes across confidence bins. Overall, we observe that high-confidence regions ($c\ge 0.9$) achieve high precision with substantial coverage.

\begin{table}[h]
\centering
\small
\setlength{\tabcolsep}{4pt} 
\resizebox{\columnwidth}{!}{%
\begin{tabular}{lcccc} 
\toprule
\multirow{2}{*}{\shortstack{Top-mass\\slice}} & \multicolumn{2}{c}{Accept} & \multicolumn{2}{c}{Reject} \\
\cmidrule(lr){2-3}\cmidrule(lr){4-5}
& Precision (\%) $\uparrow$ & Coverage (\%) $\uparrow$ & Precision (\%) $\uparrow$ & Coverage (\%) $\uparrow$ \\
\midrule
Top 1.0\%  & \textbf{97.82} & 12.74 &\textbf{96.93} & 11.36 \\
Top 3.0\%  & 96.79 & 28.91 & 96.06 & 26.58 \\
Top 5.0\%  & 95.88 & 36.84 & 95.17 & 33.71 \\
Top 7.0\%  & 95.11 & 40.41 & 94.49 & 39.18 \\
Top 9.0\%  & 94.97 & 45.02 & 93.94 & 41.12 \\
\midrule
\rowcolor{lightgray!100}
All (10\%) & 92.76 & \textbf{53.06} & 93.09 & \textbf{47.34} \\
\bottomrule
\end{tabular}%
}
\caption{Performance of high-confidence predictions (\(c\in[0.9,1.0]\)): precision and coverage for progressively larger confidence-ranked slices. Precision is higher is better $\uparrow$; coverage shows the fraction of each class captured in the slice (higher is better $\uparrow$).}
\label{tab:error_rate}
\end{table}

\paragraph{Confidence Concentration and Coverage–Confidence Patterns}
Across all models, an average of 81.6\% of predictions fall within the high-confidence range $c \in [0.8,1.0]$. In the most confident interval $c \in [0.9,1.0]$, both \textsc{accept} and \textsc{reject} achieve precision above 91\%. This indicates the presence of substantial strong / weak papers that can be triaged with minimal error: \textbf{when models are highly confident, they are usually correct.}

We further assess how precision scales with confidence by fitting separate least-squares regressions for \textsc{accept} and \textsc{reject}. The coefficient of determination ($R^2$)~\citep{piepho2019coefficient}, reported in the figure, characterizes the degree of linearity in this relationship. The results show an average $R^2$ of 0.75, indicating that precision increases with confidence with strong linearity. More details are provided in App.~\ref{sec:app_r2} and \ref{app:linear}.

\subsection{\open Helps Identify Strong/Weak Papers}
\label{subsec:workload-error}
In this section, we examine whether \open can reliably identify papers that are clear accepts or clear rejects, and thus reduce reviewers' workload. To this end, we focus on predictions for which the model is highly confident (\(c \in [0.9,1.0]\)) and analyze the corresponding precision using the \texttt{Qwen3-4B} model trained on the balanced dataset. We rank these predictions by their confidence scores \(c\) and take the top-\(K\%\) mass within this band, with \(K \in \{1,3,5,7,9\}\) (i.e., in 2\% increments). For each slice, we report per-class \emph{precision} and \emph{coverage}. 

Tab.~\ref{tab:error_rate} reveals encouraging results for workload reduction. When we consider only the top 1\% most-confident predictions, the model covers 12.74\% of all accept decisions with 97.82\% precision, and 11.36\% of all reject decisions with 96.93\% precision. As the confidence threshold is relaxed, coverage increases at the cost of moderate accuracy loss.  \textbf{In practical terms, if the model makes 500 accept predictions, the 64 most-confident ones would contain fewer than two mistakes.} 



\section{Conclusion}
We presented \open, a framework for directly predicting conference acceptance from manuscripts. 
By converting figures into structured textual surrogates through IFTS and training generative LLMs with VDLL and ABR, \open overcomes key limitations of both text-only and multimodal models in long-document, high-noise classification.
Experiments show that \open achieves strong and consistent gains across subfields and produces highly reliable predictions in its highly confident regime.
These results should not be construed as a replacement for human reviewers. Instead, they indicate that AI-assisted triage of submission, for example, focusing human effort on the most uncertain and ambiguous cases, is already within reach. 

\clearpage

\section{Limitations}
Despite its strong empirical performance, PaperPred has several important limitations that should be acknowledged.
First, our evaluation is restricted to ICLR 2024-2025 submissions. Conference cultures, reviewer behavior, and acceptance criteria vary substantially across venues (e.g., ACL, NeurIPS, ICML), and models trained on ICLR data may not generalize without retraining or adaptation. The model may also capture venue-specific artifacts, such as formatting norms, paper length distributions, or typical figure styles, rather than universal notions of scientific quality.

\bibliography{custom}

\clearpage
\appendix

\section{Data Collection and Pre-processing}\label{app:data_collection}


\begin{table}[h]
\centering
\begin{threeparttable}
\small
\begin{tabular}{@{}lccc|ccc@{}}
\toprule
 & \multicolumn{3}{c}{ICLR 2025} & \multicolumn{3}{c}{Balanced} \\
\cmidrule(lr){2-4} \cmidrule(lr){5-7}
\textbf{Domain} & \textbf{Size} & \textbf{Accept} & \textbf{Reject} & \textbf{Size} & \textbf{Accept} & \textbf{Reject} \\
\midrule
LLM    & 3,716 & 1,253 & 2,463 & 3,238 & 1,619 & 1,619 \\
CV     & 2,779 &   951 & 1,828 & 3,520 & 1,760 & 1,760 \\
RL     & 1,253 &   440 &   813 & 1,526 &   763 &   763 \\
Theory & 1,741 &   625 & 1,116 & 1,974 &   987 &   987 \\
\midrule
Combined & 9,489 & 3,269 & 6,220 & 10,258 & 5,129 & 5,129 \\
All      & 11,601 & 4,000 & 7,601 & 10,258 & 5,129 & 5,129 \\
\bottomrule
\end{tabular}
\caption{Data distribution across four domains for two dataset configurations for ICLR 2025 \text{(imbalance)} and the label balanced set.}
\label{tab:dataset_distribution}
\end{threeparttable}
\end{table}

We collect all ICLR 2025 and 2024 submissions and their corresponding final decisions (\textit{accepted} or \textit{rejected}) via the \openreview{} \texttt{API-V2}. All acquired data complies with the Creative Commons Attribution 4.0 International (CC BY 4.0) license.

The papers were further partitioned into four main subfields based on title keywords: Large Language Models (LLM), Computer Vision (CV), Reinforcement Learning (RL), and Theoretical (Theory). Papers that do not fall into these categories are left for future discussion. Summary counts for each subfield are reported in Table~\ref{tab:dataset_distribution}.

From the collected submissions, we construct two distinct datasets for our analysis: a complete ICLR2025 dataset as well as balanced domain-specific datasets by combining papers from both ICLR 2024 and 2025 to ensure equal representation of accepted and rejected papers, addressing potential class imbalance issues that could bias our analysis.

We employ \textsc{MinerU}~\citep{wang2024mineruopensourcesolutionprecise}, an OCR-based tool, to extract structured content from the collected PDFs..

\textsc{MinerU} processes each document by separating text, images, tables, and equations, and generates a structured \texttt{JSON} representation. 
From this output, we retain only elements labeled as figures, tables, or equations, and restricted text extraction to the title, abstract, and introduction sections for use in our prediction model.\footnote{Manual spot-checking confirmed high quality of the extracted content.}
The final representation for each paper consisted of clean text files for the targeted sections, alongside organized visual elements paired with their original captions.

\section{Prompt Template}
\label{sec:app_prompt_template}

We design an instructive prompt template that presents the paper’s features within a natural-language query and guides the model to generate a decision token corresponding to one of the two target classes: \textit{accept} or \textit{reject}. 
\begin{PathExampleBox}[Input Example]
\small
\textbf{Template} $\phi$:\\
\texttt{You are an expert reviewer. Read the paper content and decide if it should be accepted.}\\
\texttt{Paper content:} \(\langle x\rangle\) \\ 
\texttt{Decision: } 
\end{PathExampleBox}

Given a paper input instance $x$ and prompt template $\phi(x)$, the model defines a conditional probability over the \emph{label verbalizer}~\cite{tam-etal-2021-improving}.

\section{Continual Pre-training}
\label{sec:app_cpt}

\subsection{Motivation}
Continual pre-training (CPT) adapts a strong general-purpose language model to the peer-review domain by further training on large-scale, unlabeled scientific corpora. Unlike supervised fine-tuning, CPT retains the original causal language modeling objective, thereby aligning the model’s generative priors with the linguistic and structural regularities of academic manuscripts. This is particularly important in OpenReviewer, where downstream tasks rely on prompt-conditioned generation rather than explicit classification heads. This section will describe the training detail used for CPT.

\subsection{Training Description}
We first conduct continual pre-training of the backbone LLM on unlabelled dataset to adapt general-purpose base models to the academic peer-review scenario before fine-tuning on the classification task~\citep{gururangan-etal-2020-dont, yang2024lifelong}.
The training objective follows the typical next-token prediction, formalized as: 
\begin{equation}
\mathcal{L}_{\text{CPT}} = - \sum_{t=1}^{T} \log P_\theta(x_t \mid x_{<t}),
\end{equation}  
which maximizes the likelihood of generating each token $x_t$ given its preceding context $x_{<t}$ and model parameters $\theta$. 
We present the effectiveness of CPT in the Table~\ref{tab:cpt}. Unless otherwise specified, CPT is used as the default post-training strategy for our textual models before fine-tuning.

\begin{table}[t]
\centering
\small
\setlength{\tabcolsep}{6pt}
\renewcommand{\arraystretch}{1.08}
\begin{tabular}{@{}l c@{}}
\toprule
\textbf{Backbone (CPT + SFT)} & \textbf{Avg.\ Acc.\ (\%) $\uparrow$} \\
\midrule
\texttt{Qwen3-4B}  & 76.2 \\
\texttt{Qwen3-8B}  & 78.0 \\
\texttt{Qwen3-14B} & 78.8 \\
\bottomrule
\end{tabular}
\caption{SFT results on the balanced ICLR dataset with CPT-enabled backbones.}
\label{tab:cpt}
\end{table}

\subsection{Input Setting}
We construct the CPT corpus by aggregating unlabeled texts from academic paper PDFs processed with MinerU. Each anonymous document is concatenated with an EOS separator, tokenized using the model’s native tokenizer, and packed into fixed-length blocks of size $B$ (default $B=2048$). This block-packing strategy eliminates under-filled sequences and ensures efficient utilization of training batches. The input IDs and labels are identical, enabling pure causal next-token prediction.

This preprocessing not only exposes the model to scientific writing styles, rhetorical markers, and citation format, etc. but also reduces the domain gap between generic pre-training corpora and the specialized peer-review domain.

\begin{figure}[h]
  \centering
  \begin{minipage}[t]{0.48\linewidth}
    \centering
    \includegraphics[width=\linewidth]{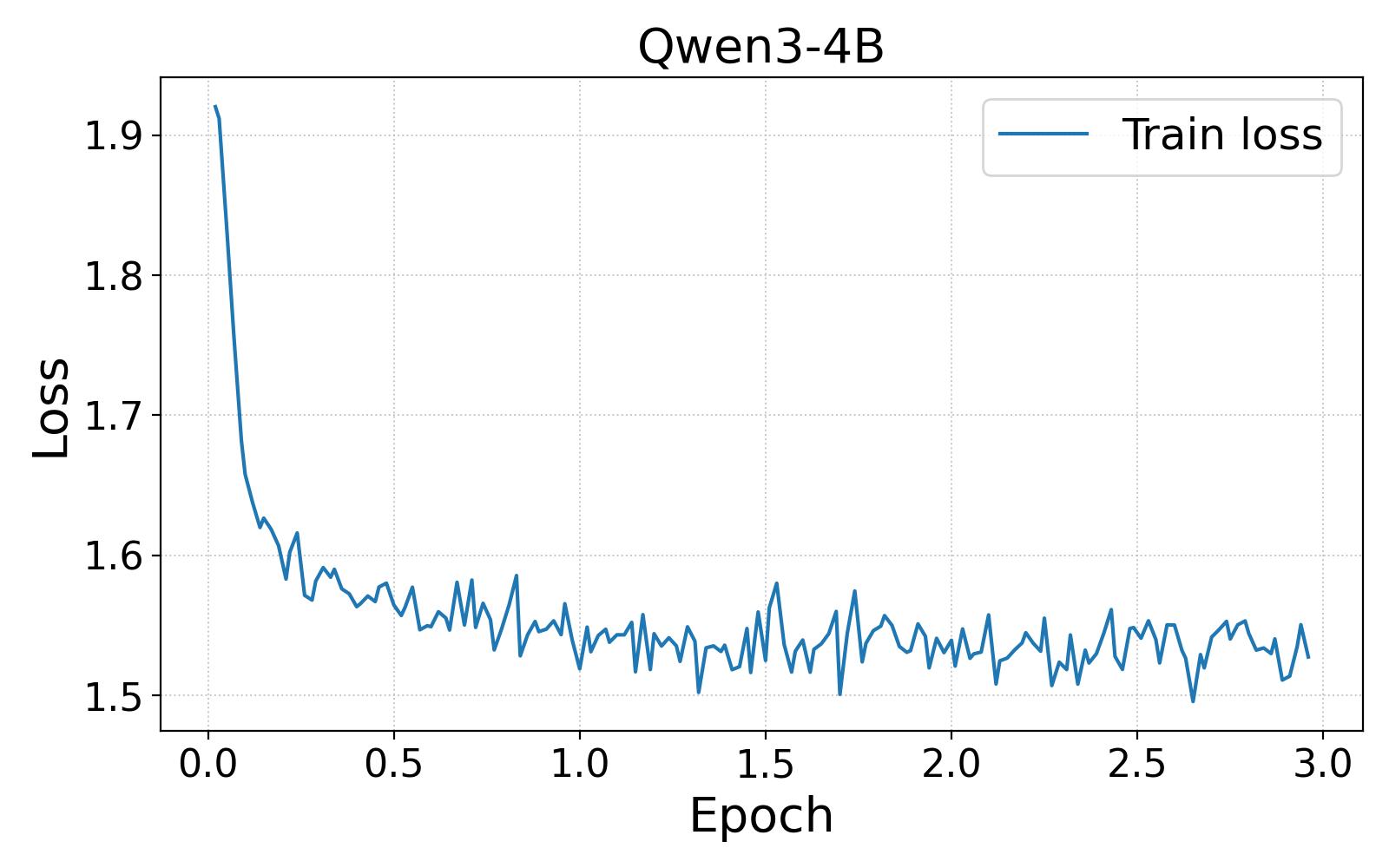}
    \vspace{2pt}
  \end{minipage}\hfill
  \begin{minipage}[t]{0.48\linewidth}
    \centering
    \includegraphics[width=\linewidth]{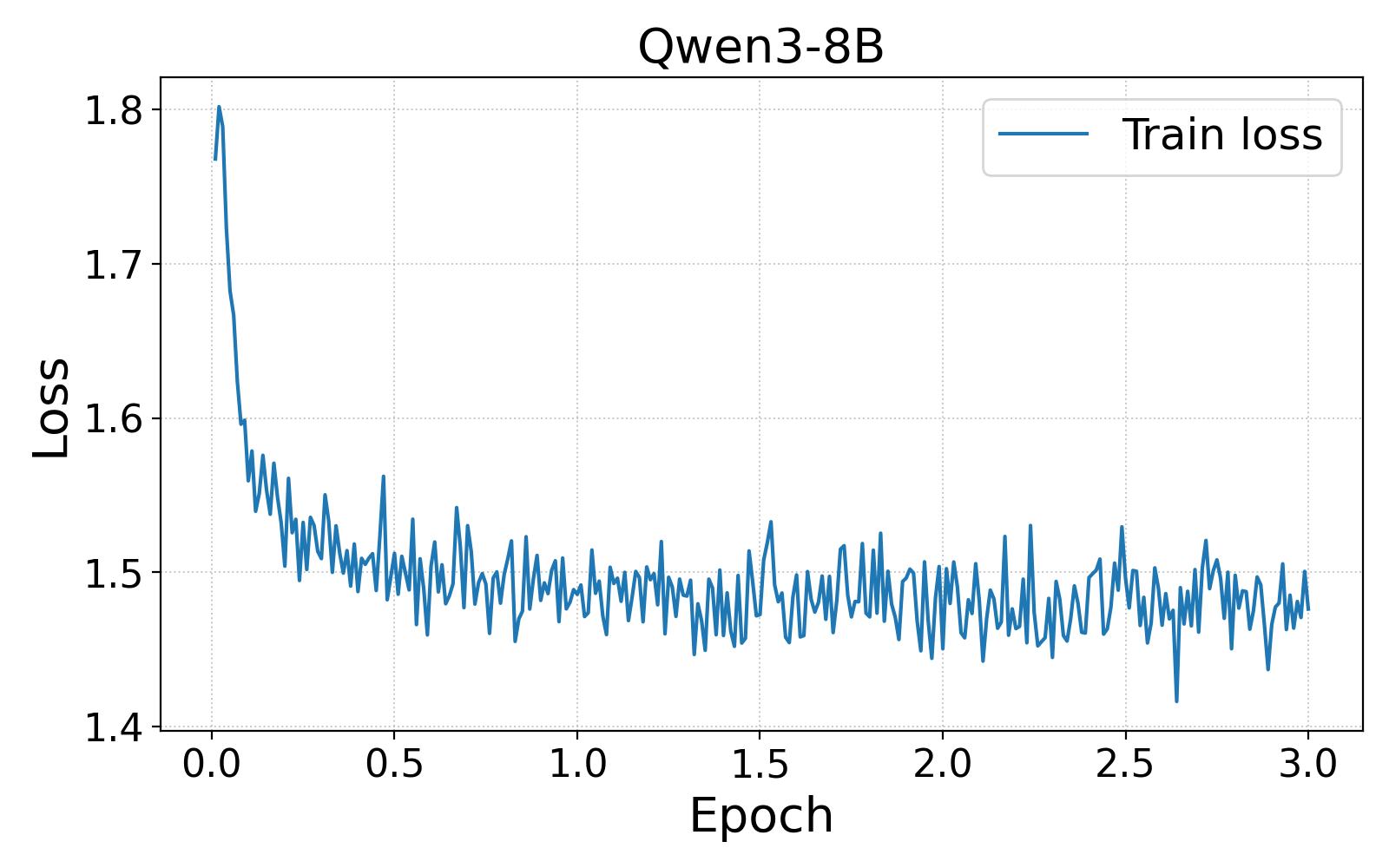}
    \vspace{2pt}
  \end{minipage}
  \caption{Continual pre-training loss results of Qwen3-4B and Qwen3-8B on the balanced dataset corpus.}
  \label{fig:cpt_side_by_side}
\end{figure}

\section{Figure Distillation Prompt}
\label{app:fig-distill}

We distill each extracted paper figure into a compact textual surrogate using a two-pass vision--language prompting procedure.

\paragraph{Pass 1: Type tagging.}
Given a figure image, the model must output \emph{exactly one} label from the following closed set (no additional text). Figures predicted as \texttt{Other} are skipped (or minimally serialized) to conserve context budget.

\paragraph{Pass 2: Structured description (layout-centric surrogate).}
For non-\texttt{Other} figures, we generate a description that emphasizes: (1) panel/subplot count and spatial arrangement; (2) visible primitives (lines, bars, points, images, arrows, annotations, text blocks); (3) an explicit \texttt{unreadable} tag whenever fine-grained text/details cannot be reliably interpreted; and (4) a strict integer quality score in $[1,10]$ as a coarse proxy for presentation clarity. 

\begin{PathExampleBox}[Pass 1 Prompt :Type Tagging]
\small
\textbf{System:} You are an expert in scientific figure design for top-tier AI conferences. Classify the figure type.\\

\textbf{User:} Look at this figure and decide its type. Respond with EXACTLY ONE of the following options (no extra words):\\

\hspace*{1em}-- Teaser Image\\
\hspace*{1em}-- Architecture Diagram\\
\hspace*{1em}-- Plots / Charts\\
\hspace*{1em}-- Qualitative Examples\\
\hspace*{1em}-- Other\\

\emph{[image]}
\end{PathExampleBox}

\begin{PathExampleBox}[Pass 2 Prompt: Structured Description]
\small
\textbf{System:} 
You are a senior, critical but honest reviewer for top-tier AI conferences. You are an expert in Scientific Visualization. OBJECTIVELY DESCRIBE what is visible.\\

\textbf{User:} 
The figure has been classified as: \{\texttt{FIGURE\_TYPE}\}.\\

First, briefly restate the figure in your own words.\\

Second, follow these instructions:\\

(1) Identify the type of figure.\\
(2) Describe the overall layout (number of panels/subplots and their arrangement).\\
(3) List all visual elements present (e.g., lines, bars, points, images, annotations, text blocks).\\
(4) If some text or details are too small or unreadable, explicitly say \texttt{unreadable} instead of guessing.\\

Then give a strict quality score from \textbf{1--10}.\\

\emph{[image]}
\end{PathExampleBox}

The resulting surrogate is stored alongside the predicted type and later inserted near the figure’s original position during Interleaved Figure--Text Serialization (IFTS).

\begin{figure*}[t]
    \centering
    \includegraphics[width=\textwidth]{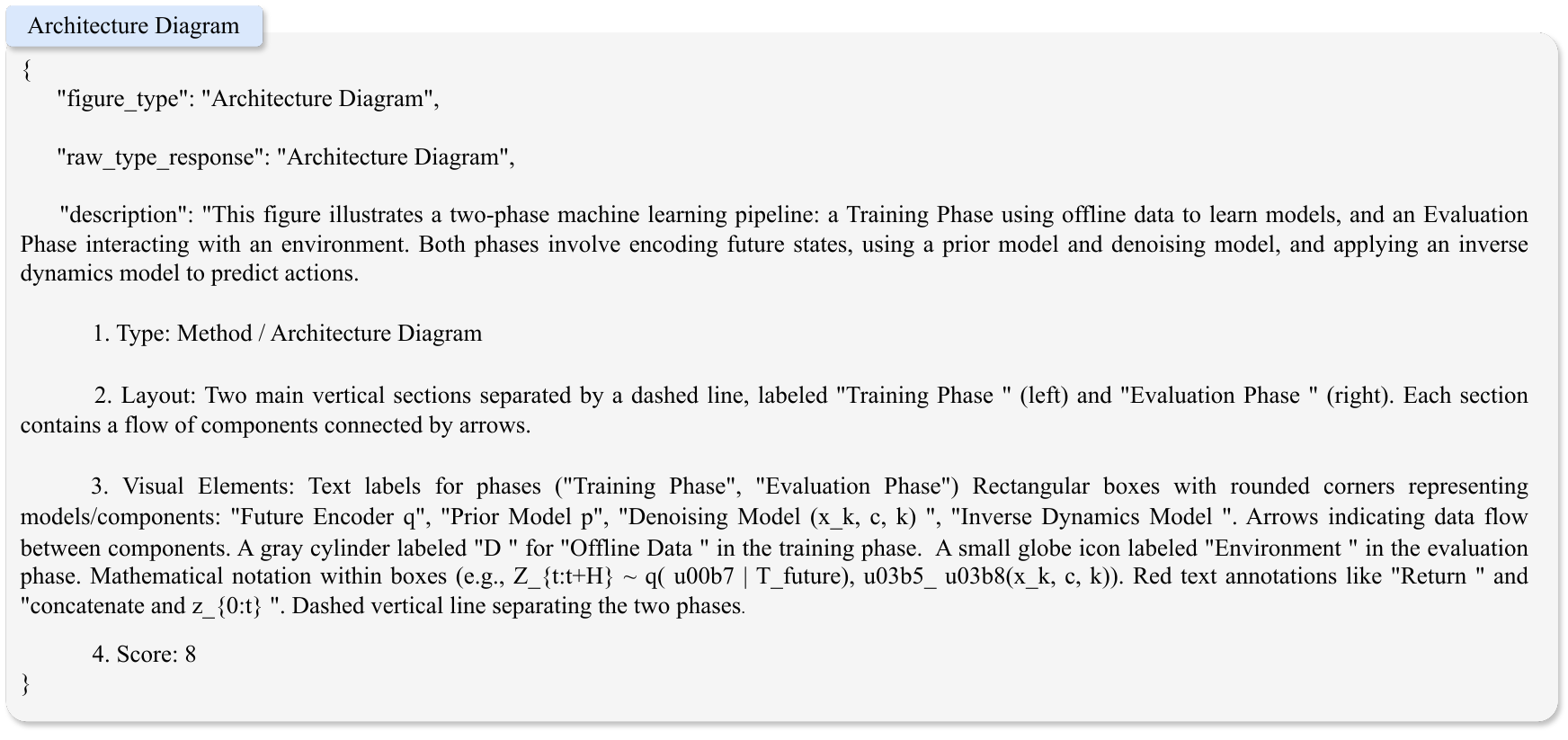}\\[6pt]
    \includegraphics[width=\textwidth]{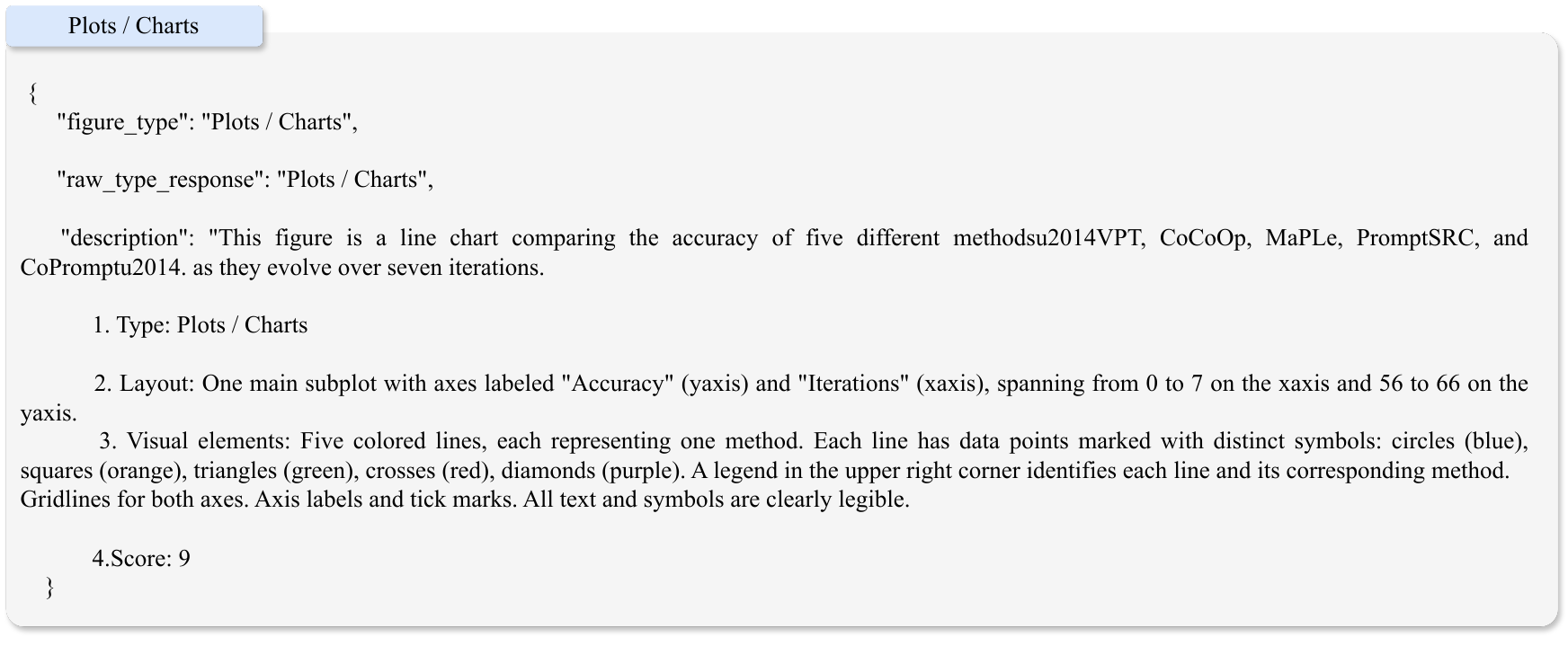}
    \caption{Qualitative examples of the two-pass figure distillation outputs (type tagging + structured description), part 1/2.}
    \label{fig:fig_distill_examples_a}
\end{figure*}

\begin{figure*}[t]
    \centering
    \includegraphics[width=\textwidth]{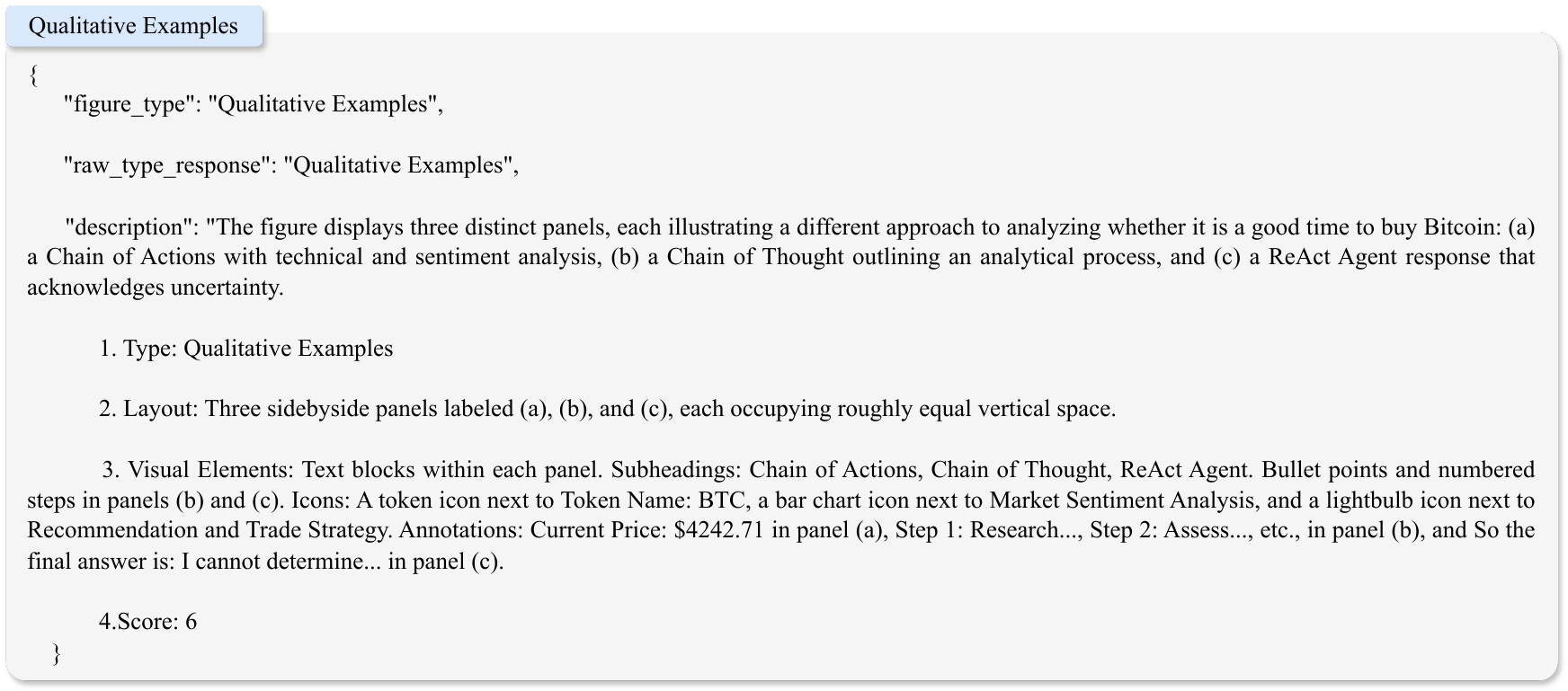}\\[6pt]
    \includegraphics[width=\textwidth]{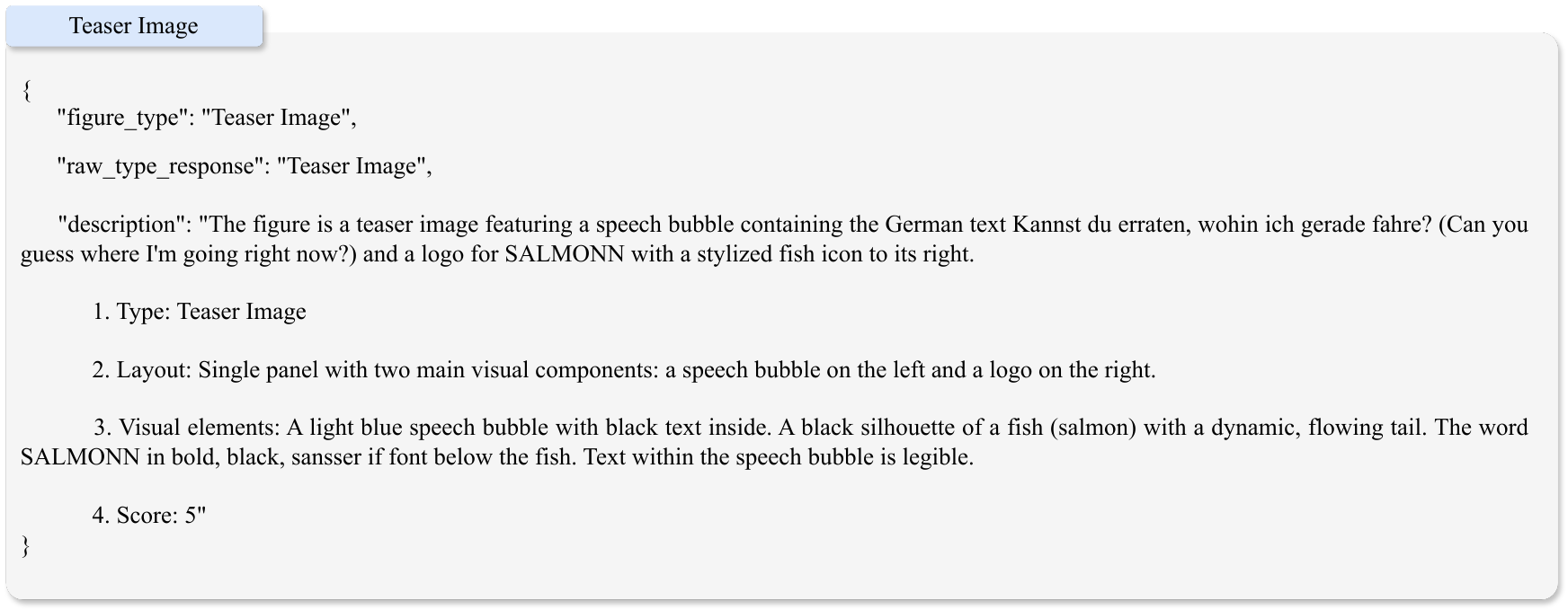}
    \caption{Qualitative examples of the two-pass figure distillation outputs (type tagging + structured description), part 2/2.}
    \label{fig:fig_distill_examples_b}
\end{figure*}

We provide qualitative examples of the figure distillation in Figures~\ref{fig:fig_distill_examples_a} and~\ref{fig:fig_distill_examples_b}.

\begin{table*}[!t]
  \centering
  \caption{Performance (\%) of Qwen2.5-VL-3B on the balanced dataset across four domains, evaluated under two input settings: (i) text+image and (ii) text-only. Mac-P and Mac-R denote macro-precision and macro-recall, respectively.}
  \label{tab:vlm_under}
  \begin{threeparttable}

    \resizebox{\textwidth}{!}{%
      \begin{tabular}{@{}ccV*{1}{>{\columncolor{lightgray!100}}M M M M}V*{1}{>{\columncolor{lightgray!100}}M M M M}V*{1}{>{\columncolor{lightgray!100}}M M M M}V*{1}{>{\columncolor{lightgray!100}}M M M M}V*{1}{>{\columncolor{lightgray!100}}M M M M}@{}}
        \midrule
        & \multirow{2}{*}{\makecell{\rule{0pt}{2.3ex}\small\textsc{Sub-}\\ \small\textsc{Domain}}}
        & \multicolumn{4}{c}{\small \textbf{\textsc{All}}} 
        & \multicolumn{4}{c}{\small \textbf{\textsc{LLM}}}
        & \multicolumn{4}{c}{\small \textbf{\textsc{CV}}}
        & \multicolumn{4}{c}{\small \textbf{\textsc{RL}}}
        & \multicolumn{4}{c}{\small \textbf{\textsc{Theory}}}\\
        \cmidrule(lr){3-6}\cmidrule(lr){7-10}\cmidrule(lr){11-14}\cmidrule(lr){15-18}\cmidrule(lr){19-22}
        & & {\small\textsc{Acc}} & {\small\textsc{Mac-P}} & {\small\textsc{Mac-R}} & {\small\textsc{F1}}
          & {\small\textsc{Acc}} & {\small\textsc{Mac-P}} & {\small\textsc{Mac-R}} & {\small\textsc{F1}}
          & {\small\textsc{Acc}} & {\small\textsc{Mac-P}} & {\small\textsc{Mac-R}} & {\small\textsc{F1}}
          & {\small\textsc{Acc}} & {\small\textsc{Mac-P}} & {\small\textsc{Mac-R}} & {\small\textsc{F1}}
          & {\small\textsc{Acc}} & {\small\textsc{Mac-P}} & {\small\textsc{Mac-R}} & {\small\textsc{F1}} \\
        \midrule
        \multirow{2}{*}{\rotatebox{90}{\small\texttt{Qwen-VL}}}
          & \small{txt\&img} &  \secondbest{68.2} & \secondbest{68.6} & \textbf{67.8} & \textbf{67.7} & \textbf{74.2} & \textbf{75.5} & \textbf{74.5} & \textbf{74.1} & \textbf{70.0} & \textbf{70.1} & \textbf{69.8} & \textbf{69.8} & \textbf{65.7} & \textbf{66.2} & \textbf{65.8} & \textbf{65.5} & \textbf{61.5} & \textbf{62.6} & \secondbest{60.5} & \secondbest{59.3}   \\
          \midrule
          & \small{txt}      & 64.4 & \textbf{69.2} & 65.3 & 62.7 & \secondbest{69.9} & \secondbest{70.2} & \secondbest{70.3} & \secondbest{69.9} & \secondbest{69.0} & \secondbest{69.1} & \secondbest{68.8} & \secondbest{68.8} & \secondbest{60.6} & \secondbest{62.5} & \secondbest{60.5} & \secondbest{58.8} & \textbf{61.5} & \secondbest{61.4} & \textbf{61.1} & \textbf{61.1} \\
    \bottomrule
  \end{tabular}%
}
    \vspace{0.3ex}
    \begin{tablenotes}\small
      \item[*] Baseline models. Random guess baseline accuracy is 50\%.
    \end{tablenotes}
  \end{threeparttable}
\end{table*}

\section{Why do VLMs underperform on this task?}
Empirically, we observe that multimodal baselines underperform strong text-only LLMs on acceptance prediction (Table~\ref{tab:extended-balanced}), even when both textual content and figures are provided as input. A key reason is that figures in scientific papers rarely stand alone: correct interpretation typically depends on surrounding context such as formal definitions, experimental settings, baseline descriptions, and stated limitations. Meanwhile, many VLMs struggle with long-range coherence and fine-grained reasoning over lengthy, formula-heavy text~\citep{liu2023visual,li2023blip}, which is essential for this task. To assess the text-reasoning ability of VLMs, we conduct an ablation study that evaluates their performance when only text is provided. The results are shown in Table~\ref{tab:vlm_under}. The weak performance of VLMs in the text-only setting suggests that images are an important modality for these models. To mitigate these limitations, IFTS leverages VLMs for visual extraction and delegates long-context reasoning and decision modeling to text-only LLMs.

\section{Reweighting Boundary Ablation Study}
\label{app:abr}

We ablate the ABR borderline reweighting factor $\alpha$ in Eq.~(5),
while keeping the borderline band $R_{\mathrm{bd}}$ and all other training settings fixed.
We sweep $\alpha \in \{0.5,\,0.75,\,1.0,\,1.25,\,1.5,\,2.0\}$.

Table~\ref{tab:abr-alpha} shows that \textbf{upweighting borderline cases consistently performs best}, with
the strongest results at $\alpha>1$ (peaking around $\alpha=1.25$). In contrast, downweighting
($\alpha<1$) underfits the brittle boundary region and is worse than the no-ABR baseline ($\alpha=1$),
while very large weights (e.g., $\alpha=2.0$) begin to plateau.

\begin{table}[t]
\centering
\small
\setlength{\tabcolsep}{5pt}
\renewcommand{\arraystretch}{1.08}
\begin{tabular}{@{}lrr@{}}
\toprule
$\alpha$ & Avg.\ Acc.\ (\%) $\uparrow$ & Macro-F1 (\%) $\uparrow$ \\
\midrule
0.50 & 79.1 & 79.0 \\
0.75 & 79.6 & 79.4 \\
1.00 (no ABR) & 79.0 & 79.9 \\
\textbf{1.25} & \textbf{80.0} & 80.8 \\
1.50 & 78.5 & 78.8 \\
2.00 & 79.6 & 80.5 \\
\bottomrule
\end{tabular}
\caption{ABR weight-factor ablation on the class-balanced ICLR test set with Qwen3-8B as the backbone model. Upweighting borderline samples
($\alpha>1$) yields the best performance; downweighting ($\alpha<1$) is consistently worse.}
\label{tab:abr-alpha}
\end{table}

\section{$R_2$ Derivation}
\label{sec:app_r2}

We quantify how reliability scales with certainty by \emph{separately for each predicted class} (\textsc{accept}, \textsc{reject}) fitting an ordinary least squares line to bin-level precision vs.\ confidence (using the \emph{filtered bin midpoints} as $x$):

Given paired points $\{(x_i,y_i)\}$ where $x_i$ is the confidence-bin midpoint and $y_i$ the corresponding precision:
\begin{align}
y &= m x + b,\\
SS_{\text{res}} &= \sum_i (y_i - \hat{y}_i)^2,\\
SS_{\text{tot}} &= \sum_i (y_i - \bar{y})^2,\\
R^2 &= 1 - \frac{SS_{\text{res}}}{SS_{\text{tot}}}.
\end{align}

\paragraph{Interpretation.}
\begin{itemize}
\item $R^2 = 1$: perfect linear fit.
\item $R^2 = 0$: no better than predicting the mean $\bar{y}$.
\item $R^2 < 0$: worse than predicting the mean.
\end{itemize}




\section{Linear Precision--Confidence Relationship}
\label{app:linear}

A key requirement for confidence-stratified triage is that the model's self-reported confidence meaningfully correlates with empirical reliability. In this appendix, we quantify the relationship between confidence and precision and show that, across model sizes and training variants, precision increases approximately linearly with confidence.

\paragraph{Setup.}
For each example, we define confidence as the absolute class-probability gap at the decision position:
\begin{equation}
c \;=\; \lvert p_{\text{yes}} - p_{\text{no}} \rvert \;=\; \lvert 2p_{\text{yes}} - 1 \rvert \in [0,1],
\end{equation}
where \(p_{\text{yes}}\) and \(p_{\text{no}}\) are the softmax-normalized probabilities over the two decision tokens (cf.\ Eq.~(8)). We bucket predictions into confidence bins \(B_j\) and compute, for each class \(y\in\{\textsc{accept},\textsc{reject}\}\), the empirical precision within each bin:
\begin{equation}
\mathrm{P}_y(B_j) \;=\;
\frac{\#\{\hat{y}=y \wedge y=y^\star \wedge c\in B_j\}}
{\#\{\hat{y}=y \wedge c\in B_j\}}.
\end{equation}
In Fig.~\ref{fig:confidence}, bins are plotted by their midpoints (e.g., \(0.95\) for \([0.9,1.0]\)).

\paragraph{Linear fit and goodness-of-fit.}
To quantify the trend, we fit an ordinary least squares (OLS) regression separately for each class:
\begin{equation}
\mathrm{P}_y(B_j) \;=\; \beta_{0,y} + \beta_{1,y}\,\mathrm{mid}(B_j) + \epsilon_j,
\end{equation}
and report the coefficient of determination $R^2_y$.

\paragraph{Results.}
Table~\ref{tab:r2-prec-conf} summarizes \(R^2\) values for \textsc{accept} and \textsc{reject} across PaperPred variants. We observe consistently positive, near-linear precision--confidence trends, with \(R^2\) typically in the \(0.67\)–-\(0.88\) range. This supports using confidence as a practical ranking signal for triage: higher-confidence predictions tend to be more reliable.

In addition, the highest-confidence region \([0.9,1.0]\) yields strong empirical precision (shown in violet in Fig.~\ref{fig:confidence}), ranging from \(91.4\%\) to \(94.7\%\) across the displayed configurations, reinforcing the feasibility of routing only lower-confidence cases to deeper human review.

\begin{table}[t]
\centering
\small
\resizebox{\linewidth}{!}{%
\begin{tabular}{lcccc}
\toprule
\textbf{Backbone} & \textbf{Variant} & $R^2_{\textsc{accept}}$ & $R^2_{\textsc{reject}}$ & \textbf{P.\@ in $[0.9,1.0]$} \\
\midrule
\multirow{3}{*}{PaperPred-4B} & SFT & 0.85 & 0.79 & 92.4\% \\
 & SFT + IFTS & 0.81 & 0.81 & 91.4\% \\
 & SFT + IFTS + ABR & 0.88 & 0.79 & 93.5\% \\
\midrule
\multirow{3}{*}{PaperPred-8B} & SFT & 0.73 & 0.67 & 93.2\% \\
 & SFT + IFTS & 0.75 & 0.76 & 94.7\% \\
 & SFT + IFTS + ABR & 0.71 & 0.75 & 94.6\% \\
\bottomrule
\end{tabular}%
}
\caption{Linearity of the precision--confidence relationship, measured by $R^2$ computed over confidence bins, separately for \textsc{accept} and \textsc{reject}. The last column reports empirical precision among predictions in the highest-confidence bin \([0.9,1.0]\) (as displayed in Fig.~\ref{fig:confidence}).}
\label{tab:r2-prec-conf}
\end{table}

\paragraph{Takeaway.}
While this analysis does not claim full probability calibration, it demonstrates that PaperPred's confidence score is a strong \emph{ranking} signal: confidence monotonically (and approximately linearly) tracks empirical precision, enabling reliable confidence-stratified triage.

\section{Ethical Consideration}
This work explores automated prediction of peer-review outcomes, a task with direct implications for the scientific publication process. While PaperPred is designed as a decision-support tool, its misuse could affect fairness, diversity, and research incentives.


First, over-reliance on high-confidence predictions, particularly in triage workflows, could lead human reviewers or program committees to defer to the model, even when it is wrong or when a paper requires nuanced judgment. We therefore stress that PaperPred should be used only to prioritize review effort, not to make or justify final acceptance decisions.

The system may also reproduce inequities embedded in prior review processes. Even with anonymization, implicit signals such as citation patterns, dataset choices, or writing styles can correlate with institutional or demographic factors. Without careful auditing, an acceptance predictor could reinforce historical disparities in publication outcomes.

Finally, the data used in this study consist of publicly available submissions and decisions from OpenReview. Although these are accessible, the application of predictive models to individual submissions should respect community norms around confidentiality and responsible use.

We encourage future deployments to include transparency mechanisms, bias evaluations, and clear policies limiting how automated acceptance predictions can be used in real peer-review settings.

\clearpage

\end{document}